\documentclass[11pt]{article}

\usepackage[preprint]{acl}

\usepackage{times}
\usepackage{latexsym}

\usepackage[T1]{fontenc}

\usepackage[utf8]{inputenc}

\usepackage{microtype}

\usepackage{inconsolata}

\usepackage{graphicx}

\usepackage{multirow}
\usepackage{amsmath}
\usepackage{xcolor}
\usepackage{array}
\usepackage{booktabs}
\usepackage{needspace}

\newif\ifrevisionred
\revisionredtrue
\newcommand{\revisioncolor}{\color{red}\hypersetup{citecolor=red,linkcolor=red,urlcolor=red}}
\DeclareRobustCommand{\rev}[1]{\ifrevisionred{\revisioncolor#1}\else#1\fi}
\newenvironment{revision}{\begingroup\ifrevisionred\revisioncolor\fi}{\endgroup}
\AtBeginEnvironment{thebibliography}{%
  \let\revisionbibitem\bibitem
  \renewcommand{\bibitem}[2][]{%
    \revisionbibitem[#1]{#2}\color{black}%
    \hypersetup{citecolor=darkblue,linkcolor=darkblue,urlcolor=darkblue}%
    \ifrevisionred
      \ifboolexpr{test {\ifstrequal{#2}{derczynski2017wnut}} or
        test {\ifstrequal{#2}{rucker2023cleanconll}} or
        test {\ifstrequal{#2}{liu2021crossner}} or
        test {\ifstrequal{#2}{ehrmann2022hipe}} or
        test {\ifstrequal{#2}{thompson2016himera}} or
        test {\ifstrequal{#2}{mohan2019medmentions}} or
        test {\ifstrequal{#2}{lin2017focal}} or
        test {\ifstrequal{#2}{li2020dice}} or
        test {\ifstrequal{#2}{bert}}}{\revisioncolor}{}%
    \fi}}
\revisionredfalse
\title{Understanding the Impact of Label Space Design in \\ Named Entity Recognition}

\author{
  \textbf{Rafael Oleques Nunes},
  \textbf{Dennis Giovani Balreira} \and
  \textbf{Joel Luís Carbonera}
  \\
  Federal University of Rio Grande do Sul
  \\
  Porto Alegre, Brazil
  \\
  \texttt{\{ronunes,dgbalreira,jlcarbonera\}@inf.ufrgs.br}
}

\begin{document}
\maketitle
\begin{abstract}
Standard neural NER models jointly predict entity boundaries and types in a
single label space. \rev{Our main study compares this approach with a
two-stage pipeline and a single-encoder multi-task model on 11 Portuguese
corpora. A complementary evaluation on 11 English corpora examines whether
the main findings also hold beyond Portuguese. Both factored models improve
macro-F1 by about six points over joint tagging, with statistically
significant gains in each collection. Larger Pipeline gains
are associated with less frequent entity types, and the multi-task results
show that the improvement is also obtained with a single encoder.
Separating the stages also helps explain where errors arise and motivates
span verification, which improves mean F1 in both collections. English
error analyses reveal a trade-off: verification reduces spurious spans but
misses more entities. These findings show how label-space design affects
performance across entity types and how examining individual stages can
guide further improvements.}

\end{abstract}

\section{Introduction}

A Named Entity Recognition (NER) model must decide two things: whether
a span is an entity and which entity type it belongs to \cite{marrero2013named}. In standard sequence
tagging formulations, these decisions are coupled in a single label space. For
$k$ entity types, a BIO tagger predicts among $2k{+}1$ labels, requiring the
model to distinguish boundaries and types simultaneously \cite{hu2024deep}. Span-based systems
use different prediction mechanisms, but they similarly compare candidate
entities against the full type inventory \cite{eberts2020span, yang2025miss}. As a result, frequent and rare
entity types share the same decision space even when their training evidence
differs substantially.

This creates a potential disadvantage for low-frequency types. NER datasets
\rev{typically contain highly imbalanced classes:} some types appear thousands
of times, while others occur only a handful of times \cite{nemoto2024majority, liu2023lada}. A rare type must
therefore compete within the same prediction space as much more common types,
but the magnitude of this effect and whether it can be reduced by changing
the organization of the label space remain unclear.

We study this question by separating boundary detection from type prediction.
We compare a conventional joint tagger with two factored alternatives. The
first is a two-stage pipeline that extracts entity spans using a
type-independent boundary detector and subsequently assigns their types. The
second is a parameter-matched multi-task model that keeps a single encoder but
uses separate heads for boundaries and types. \rev{Comparing these models
tests whether the observed pattern requires an additional encoder.}

\begin{revision}
Our main evaluation focuses on 11 Portuguese corpora. A complementary
evaluation on 11 English corpora checks whether the main findings recur
in a well-studied NER setting outside Portuguese. Both factored models
improve macro-F1 by about six points over Joint in each collection, while
their micro-F1 differences are not statistically significant. Larger Pipeline
gains are associated with less frequent types, suggesting that the choice
of label space matters for performance across the entity inventory.
The single-encoder model reproduces this pattern within the same encoder
budget as Joint.
\end{revision}

Beyond accuracy, factorization provides a different view of NER errors.
\rev{Examining boundary detection and typing separately helps identify where
the pipeline loses entities and where it assigns incorrect types. This
analysis motivates span verification, which improves mean F1 in both
language collections.} Our contributions are threefold:
\begin{enumerate}
    \item \rev{We compare joint and factored NER in Portuguese, with a
    complementary evaluation in English. Controls examine the roles of
    encoder capacity and training objectives.}
    \item \rev{We associate larger Pipeline gains with lower type frequency
    in both collections. Portuguese sensitivity analyses check whether the
    result depends on very rare types or individual corpora.}
    \item \rev{We examine boundary and typing errors separately. The
    resulting diagnostics help explain both the benefits and the losses
    introduced by span verification.}

\end{enumerate}

\section{Related Work}

\rev{Common NER formulations} represent entity recognition as a joint prediction of
boundaries and types \cite{marrero2013named, hu2024deep}. Token-classification approaches encode this coupling
through BIO labels over type-specific tags
\citep{hu2024deep}, while span-based models generate candidate
mentions and classify them against \rev{an inventory of entity classes}
\citep{seow2025review}. Although these approaches differ in
their representations and inference procedures, they generally require the
model to distinguish entity boundaries and entity categories within the same
overall prediction framework \cite{seow2025review}. This design can interact with skewed type
distributions, where some categories are substantially less frequent than
others. Existing approaches to imbalance often modify the training objective
or data distribution \cite{zheng2022distilling, niklaus2023multilegalpile, moreira-etal-2026-data}, for example through reweighting or resampling, whereas
we investigate whether changing the organization of the prediction problem
itself affects performance across entity types.

Separating extraction from typing has also been explored in prior work \cite{eberts2020span, yang2025miss}.
Split-NER \citep{arora2023split}, for example, formulates these steps as
independent question-answering tasks and studies the benefits of decoupling
them at the system level. \rev{Our study examines how this separation changes
performance across entity types and supports diagnosis of the two stages.
We compare joint and factored models, assess the pattern with a shared
encoder, and use the stage outputs to study verification.}

\section{Systems}
\label{sec:systems}

Let $x=(x_1,\ldots,x_n)$ be an input sentence and let $\mathcal{T}$ denote the set of entity types. Its gold annotation is represented as a set of typed spans
$G=\{(s,e,t)\}$, where $1 \le s \le e \le n$ are the start and end token positions of an entity mention and $t \in \mathcal{T}$ denotes its type. Unless otherwise stated, correctness is defined under strict entity-level matching, where a predicted entity is counted as correct only if both its span boundaries and type exactly match a gold annotation, following standard NER protocols \cite{tjong-kim-sang-de-meulder-2003-introduction, hu2024deep}.

\subsection{\rev{Model formulations}}

The joint baseline fine-tunes a transformer encoder for token classification
over the BIO label space
$\mathcal{L}=\{\texttt{O}\}\cup\{\texttt{B-}t,\texttt{I-}t:t\in\mathcal{T}\}$,
where $|\mathcal{L}|=2k+1$. A single token-level softmax jointly predicts
entity boundaries and types, making no explicit distinction between extraction
and typing.

The pipeline factorizes NER into two sequential stages, which we refer to as
\emph{extraction} and \emph{typing}; we use \emph{boundary detection}
interchangeably with \emph{extraction}. The extractor predicts token labels in
the reduced space
$\{\texttt{O},\texttt{B-TERM},\texttt{I-TERM}\}$, whose size is independent of
$k$. The typing stage is a separate encoder that receives a candidate span
$(s,e)$ by inserting learned markers \texttt{[E-START]} and
\texttt{[E-END]} around it and concatenating the marked sentence with the
span surface form using \texttt{[SEP]}. It then assigns one label from
$\mathcal{T}$ to the candidate span.

To disentangle extraction and typing errors, we evaluate the typing stage
under two conditions. Under \emph{oracle} spans, the classifier receives gold
boundaries, isolating typing performance. Under \emph{model} spans, it
receives the spans predicted by the extractor, yielding the complete
end-to-end pipeline. \rev{These conditions answer different questions: the oracle setting tests
typing when boundaries are supplied, while the model setting measures the
complete pipeline. With one type prediction per gold span, oracle micro-F1
is equivalent to typing accuracy. Section~\ref{sec:decomp} relates these
evaluation conditions to the pipeline's final micro-F1.}

Because the pipeline uses two independent encoders, improvements could be
attributed either to task factorization or to increased model capacity. To
control for this effect, \rev{the Multi-task model uses} a single encoder with two prediction heads:
a token-level boundary detector over the three-label space and a span-level
type classifier over $\mathcal{T}$ operating on mean-pooled span
representations. This model shares the same encoder as the joint tagger while
factorizing only the prediction heads. \rev{The boundary head learns token
labels, while the typing head learns the types of gold spans; their
cross-entropy losses are added during training. At inference, the typing
head classifies spans recovered by the boundary head.}

The two heads produce $3+k$ logits, compared with $2k+1$ for the joint
baseline. Consequently, for every $k>2$, the control contains strictly fewer
task-specific parameters than the joint tagger (e.g., $24.6$K versus $45.4$K
on \texttt{geocorpus}). \rev{This gives a single-encoder comparison with
fewer output-head parameters, as documented in Appendix~\ref{app:params}.}

Motivated by the decomposition in \S\ref{sec:decomp}, we extend the typing
stage with an additional \texttt{NULL} class and train it using negative spans
sampled from non-entity regions. During inference, spans assigned
\texttt{NULL} are discarded instead of being typed, allowing the typing model
to reject false positives produced by the extractor. We denote this variant as
\emph{Pipeline\,+\,verif.} in the experimental results.

\rev{The QA-NER baseline implements NER as extractive question answering.} For
each entity type $t\in\mathcal{T}$, the model receives a natural-language
query (e.g., ``Which entities are of type $t$?'') and predicts answer spans
using a BIO tagging head with a no-answer option. Unlike our pipeline, which
factorizes NER into extraction and typing, QA-NER factorizes the problem by
entity type through $k$ independent extraction queries. We implement this
approach under the same training and evaluation protocol as all other
systems. \rev{All QA-NER runs use our implementation of this formulation.}

\subsection{\rev{Relating boundary detection to final performance}}
\label{sec:decomp}

\begin{revision}
The pipeline can fail by missing an entity, proposing incorrect boundaries
or assigning the wrong type to a recovered entity. Let $F_e$ be boundary-only
micro-F1 and $A_M$ the typing accuracy on entities whose boundaries were
recovered correctly. If typing assigns one entity type to every proposal,
without changing the proposals or reference set, then
\begin{equation}
F1^{\mathrm{micro}}_{\mathrm{pipeline}} = A_M F_e.
\label{eq:decomposition}
\end{equation}
This is a count identity for micro-F1 and holds even when stage errors
are correlated. Macro-F1 averages type-specific scores and requires a
separate calculation. Appendix~\ref{app:oracle} gives the derivation.

Oracle typing accuracy, denoted $A_G$, is measured on all reference entities.
Using it in place of accuracy on recovered entities gives the approximation
\begin{equation}
F1^{\mathrm{micro}}_{\mathrm{pipeline}} \approx A_G F_e.
\label{eq:oracle-approximation}
\end{equation}
The two expressions agree when the recovered entities are as easy to type
as the reference set as a whole. If recovered entities are easier, the
oracle product underestimates pipeline performance; if they are harder,
it overestimates it. We examine this difference in
\S\ref{sec:decomp-results}.
\end{revision}

\section{Experimental Setup}
\label{sec:setup}

\subsection{\rev{Study scope and corpora}}
\label{sec:data-scope}

\begin{revision}
Portuguese is the main empirical setting of this study. Its 11 corpora
comprise HAREM and Mini-HAREM \citep{santos2006harem}; LeNER-Br
\citep{luz2018lener}; the two UlyssesNER-Br annotation granularities
\citep{albuquerque2022ulyssesner}; GeoCorpus-3 \citep{gomes2021portuguese};
Cacha\c{c}aNER \citep{silva2023cachacaner}; DANTEStocks
\citep{di2025dantestocks}; Bete \citep{pavanelli2023bete}; Parish Memories
\citep{vieira2021enriching}; and PPortal-NER \citep{silva-moro-2024-pportal}.
These resources span general and specialized domains, with substantial
variation in entity inventories and type frequency. The inventories
range from five to 29 types; corpus sizes and mention frequencies are
documented in Appendix~\ref{app:corpora}.

English provides a complementary setting for examining whether the main
patterns recur beyond Portuguese. We evaluate 11 English corpora:
WNUT-17 \citep{derczynski2017wnut}, CleanCoNLL \citep{rucker2023cleanconll},
the five CrossNER domains \citep{liu2021crossner}, English AjMC and HIPE-2020
from HIPE-2022 \citep{ehrmann2022hipe}, HIMERA \citep{thompson2016himera},
and a MedMentions sample \citep{mohan2019medmentions}. This collection
includes established general-domain benchmarks alongside specialized,
historical and biomedical resources. Their partition statistics are provided in Appendix~\ref{app:corpora}.

The four core systems, Joint loss controls and Pipeline frequency analyses
are evaluated in both languages. The Portuguese study also includes QA-NER,
alternative backbones, typing-input ablations, extractor transfer and
detailed robustness checks. Figures~\ref{fig:typelevel} and~\ref{fig:oracle}
present the Portuguese frequency and oracle analyses. English results and
boundary diagnostics provide complementary evidence for the main findings.
\end{revision}

\subsection{\rev{Training and evaluation protocol}}
\label{sec:protocol}
\label{sec:loss-config}

\begin{revision}
Both language collections follow the same sentence-level, five-fold
cross-validation design. Models are trained separately for each corpus,
with all systems using the same partitions and development data for
checkpoint selection. Reported scores come from the test portion of each
fold. Appendix~\ref{app:evaluation-details} gives the preprocessing and
partitioning details.
\end{revision}

\rev{The primary Portuguese systems use BERTimbau-base \citep{bertimbau};
English uses BERT-base \cite{bert}. The supporting Portuguese Pipeline
settings use XLM-R-base \citep{conneau2020unsupervised} and BERTimbau-large.}
All models are trained with AdamW using a learning rate of $2\times10^{-5}$,
batch size 16, seed 42, and mixed-precision training for up to 10 epochs. The best
checkpoint is selected on the development split. \rev{Joint and Multi-task
use development micro-F1, the extractor uses boundary micro-F1, and the
typing classifier uses macro-F1.}

\begin{revision}
For each language, we also train Joint with cross-entropy, Focal
\citep{lin2017focal}, Dice and Focal-Dice \citep{li2020dice}. These controls
use the same training and checkpoint-selection settings, allowing us to
examine whether changing the loss reproduces the factored models' gains.
Their results are kept separate from the primary Joint runs.
Appendix~\ref{app:evaluation-details} provides the loss settings.

\end{revision}

\subsection{\rev{Metrics and statistical analysis}}
\label{sec:stats}

We report strict entity-level precision, recall, and F1 using
\texttt{seqeval}\footnote{\href{https://github.com/chakki-works/seqeval}{github.com/chakki-works/seqeval}}.
\rev{Micro-F1 pools entity-level counts across types, while macro-F1 is the
unweighted mean of type-specific F1 scores.} Extraction models are evaluated
separately using boundary-only F1.
\rev{F1 scores in tables use the 0--1 scale; one point corresponds to $.01$.
English evaluation retains the complete reference sequence, counting
entities outside the model window as missed. Some Portuguese metrics count
a smaller reference set, as detailed in \S\ref{sec:limitations}.}

\begin{revision}
We average the five folds within each corpus and compare systems using the
11 corpus means in each language. This avoids treating folds with shared
training data as independent experiments. H1--H4 identify four planned
comparisons, each addressing a different question:
\label{sec:contrasts}
\begin{itemize}
    \item \textbf{H1 -- Factorization:} We compare Pipeline with Joint.
    This measures the change in end-to-end performance when boundary
    detection and typing are separated into two stages.
    \item \textbf{H2 -- Verification:} We compare verified Pipeline with
    plain Pipeline. This measures the additional benefit of allowing the
    typing stage to reject proposed spans.
    \item \textbf{H3 -- Complete system:} We compare verified Pipeline
    with Joint. This assesses the resulting system against the joint
    baseline, combining factorization and verification.
    \item \textbf{H4 -- Single-encoder control:} We compare Multi-task
    with Joint. This tests whether gains also occur with separate prediction
    heads inside a single-encoder model.
\end{itemize}

Each comparison is evaluated for micro- and macro-F1. We apply Holm
correction across the four tests separately for each language and metric,
using a significance threshold of $.05$. Other comparisons are exploratory.

For type-level analyses, we relate each type's Pipeline-minus-Joint F1 gain
to its log frequency. Frequency is measured by reference mention counts in
the test-fold reports. We average both the gain and log frequency across
folds, giving one observation per corpus--type pair. Mixed-effects models
separate within-corpus associations from
differences between corpora, and type-bootstrap intervals assess the
stability of the estimates.

For verification, we relate the change in micro-F1 from Pipeline to verified
Pipeline to the extractor's boundary F1. The within/between-corpus analysis
distinguishes changes across folds of the same corpus from differences
between corpus means.

We use paired Wilcoxon tests and 95\% bootstrap confidence intervals for
system comparisons, resampling at the corpus level
\citep{demvsar2006statistical, dror-etal-2018-hitchhikers, schuff2023human}.
The intervals summarize mean differences, while the Wilcoxon tests compare
paired ranks. Full primary estimates and intervals are provided in
Appendix~\ref{app:evaluation-details}.
\end{revision}

\section{Results}
\begin{table*}[t]
\centering
\small
\setlength{\tabcolsep}{4.5pt}
\begin{tabular}{lrrrr@{\hskip 14pt}rrrr}
\toprule
& \multicolumn{4}{c}{micro-F1} & \multicolumn{4}{c}{macro-F1} \\
\cmidrule(r){2-5}\cmidrule(l){6-9}
Corpus & Joint & Multi-task & Pipeline & +Verif. & Joint & Multi-task & Pipeline & +Verif. \\
\midrule
bete & .546 & .685 & .733 & \textbf{.746} & .250 & .488 & .552 & \textbf{.555} \\
parish\_memories & .599 & .604 & .610 & \textbf{.632} & .520 & .593 & .594 & \textbf{.616} \\
geocorpus & .843 & .862 & .853 & \textbf{.864} & .751 & \textbf{.845} & .827 & .837 \\
ulysses\_types & .818 & .833 & .822 & \textbf{.845} & .617 & \textbf{.751} & .726 & .749 \\
harem\_categories & .737 & .741 & .745 & \textbf{.763} & .598 & .648 & .643 & \textbf{.663} \\
mini\_harem\_cat. & .735 & .743 & .730 & \textbf{.749} & .577 & .578 & .572 & \textbf{.595} \\
ulysses\_categories & .849 & .857 & .845 & \textbf{.864} & .751 & \textbf{.809} & .788 & .807 \\
pportal-ner & .674 & .648 & .658 & \textbf{.675} & .592 & .616 & .625 & \textbf{.639} \\
DANTEStocks & .918 & .917 & .918 & \textbf{.922} & .653 & .676 & .687 & \textbf{.693} \\
cachacaNER & .922 & .920 & .919 & \textbf{.926} & .906 & .906 & .906 & \textbf{.912} \\
lener & \textbf{.927} & .909 & .916 & .922 & \textbf{.925} & .908 & .916 & .921 \\
\midrule
Mean & .779 & .793 & .795 & \textbf{.810} & .649 & .711 & .712 & \textbf{.726} \\
\bottomrule
\end{tabular}
\caption{\rev{Portuguese} per-corpus results, averaged over 5 folds. Mean fold-level standard
deviation is $0.015$ (micro) and $0.029$ (macro).}
\label{tab:main}
\end{table*}

\begin{revision}
We begin with the main Portuguese comparisons and the complementary English
evaluation. We then examine which types benefit, assess the model controls,
and use stage-level diagnostics to study verification. The auxiliary
Portuguese analyses of boundary transfer and typing inputs are reported in
Appendix~\ref{app:aux}.
\end{revision}

\subsection{\rev{Main Portuguese results}}
\label{sec:main}

\begin{table}[t]
\centering
\small
\setlength{\tabcolsep}{3pt}
\begin{tabular}{llrrl}
\toprule
\rev{ID} & Contrast & $\Delta$ & W/L & $p$ \\
\midrule
\multicolumn{5}{l}{\emph{micro-F1}} \\
H1 & Pipeline $-$ Joint    & $+.017$ & 6/5  & .83 \\
H2 & Pipe.$+$verif. $-$ Pipeline & $+.014$ & 11/0 & \textbf{.004} \\
H3 & Pipe.$+$verif. $-$ Joint    & $+.031$ & 10/1 & \textbf{.021} \\
H4 & Multi-task $-$ Joint  & $+.014$ & 7/4  & .64 \\
\midrule
\multicolumn{5}{l}{\emph{macro-F1}} \\
H1 & Pipeline $-$ Joint    & $+.063$ & 9/2  & \textbf{.010} \\
H2 & Pipe.$+$verif. $-$ Pipeline & $+.014$ & 11/0 & \textbf{.004} \\
H3 & Pipe.$+$verif. $-$ Joint    & $+.077$ & 10/1 & \textbf{.006} \\
H4 & Multi-task $-$ Joint  & $+.062$ & 10/1 & \textbf{.010} \\
\bottomrule
\end{tabular}
\caption{\rev{Portuguese results for H1--H4 using eleven paired corpus
means (definitions in \S\ref{sec:stats}).}
$\Delta$ is the paired
mean difference, W/L the win--loss record, $p$ Holm-corrected within each
family of four.}
\label{tab:primary}
\end{table}

\begin{table}[t]
\centering
\small
\setlength{\tabcolsep}{3pt}
\begin{tabular}{@{}lrrrr@{}}
\toprule
& \multicolumn{2}{c}{micro-F1} & \multicolumn{2}{c}{macro-F1} \\
\cmidrule(r){2-3}\cmidrule(l){4-5}
System & Mean $\uparrow$ & Rank $\downarrow$ & Mean $\uparrow$ & Rank $\downarrow$ \\
\midrule
\multicolumn{5}{l}{\emph{BERTimbau-base}} \\
QA-NER & .773 & 5.73 & .677 & 5.45 \\
Joint & .779 & 4.55 & .649 & 5.82 \\
Multi-task & .793 & 4.45 & .711 & 3.82 \\
Pipeline & .795 & 4.73 & .712 & 4.36 \\
Pipeline $+$ verif. & \textbf{.810} & \textbf{2.00} & \textbf{.726} & \textbf{2.27} \\
\midrule
\multicolumn{5}{l}{\emph{other encoders: not a controlled contrast}} \\
Pipeline, XLM-R-base & .791 & 4.91 & .709 & 4.82 \\
Pipeline, BERTimbau-lg & \rev{\textbf{.815}} & \rev{\textbf{1.64}} & \rev{\textbf{.745}} & \rev{\textbf{1.45}} \\
\bottomrule
\end{tabular}
\caption{\rev{Portuguese mean performance and Friedman rank.}}
\label{tab:seven}
\end{table}

\begin{revision}
The Portuguese results show a clear difference between the two evaluation
metrics (Tables~\ref{tab:main} and~\ref{tab:primary}). Pipeline (H1) and
Multi-task (H4) each gain about six macro-F1 points over Joint, and both
comparisons remain significant after Holm correction. The macro-F1 gains
occur on nine corpora for Pipeline and ten for Multi-task. Their smaller micro-F1 gains are not
statistically significant. The improvement is therefore clearest when
performance is averaged across entity types.

The single-encoder model obtains a similar macro-F1 gain to the two-stage
Pipeline. Together with the difference between the two metrics, this
motivates examining which types benefit and how the models organize their
predictions. We investigate type frequency in \S\ref{sec:typelevel} and the
model controls in \S\ref{sec:capacity}.

Table~\ref{tab:seven} places the primary systems alongside QA-NER and the
alternative Pipeline encoders. Mean F1 and mean rank summarize how these
settings perform across corpora. The primary statistical comparisons use
the paired corpus means of the shared-encoder settings in
Table~\ref{tab:primary}.

\end{revision}

\subsection{\rev{Complementary English evaluation}}
\label{sec:english}

\begin{revision}
The complementary English evaluation reproduces the main macro-F1
pattern observed in Portuguese (Table~\ref{tab:bilingual}). Pipeline gains 6.16 points over Joint, and
Multi-task gains 5.94 points. These factorization comparisons (H1 and H4)
are significant after Holm correction for macro-F1, while their micro-F1
differences are not. Full paired estimates
appear in Appendix~\ref{app:evaluation-details}, and per-corpus scores in
Appendix~\ref{app:english}.

Verification (H2) provides a further significant improvement of about one
point in each metric over Pipeline. Its micro-F1 gain appears on ten of
the eleven English corpora. Against Joint (H3), the verified pipeline has
a significant macro-F1 advantage, while the micro-F1 comparison is not
significant. Table~\ref{app:tab:primary-detail} reports all four comparisons
for both metrics.

\end{revision}

\begin{table}[t]
\begin{revision}
\centering
\small
\setlength{\tabcolsep}{3pt}
\begin{tabular}{@{}lrrrr@{}}
\toprule
& \multicolumn{2}{c}{Portuguese} & \multicolumn{2}{c}{English} \\
\cmidrule(r){2-3}\cmidrule(l){4-5}
System & Micro & Macro & Micro & Macro \\
\midrule
Joint (main) & .779 & .649 & .733 & .646 \\
Multi-task & .793 & .711 & .754 & .705 \\
Pipeline & .795 & .712 & .755 & .707 \\
Pipeline + verif. & \rev{\textbf{.810}} & \rev{\textbf{.726}} & \rev{\textbf{.763}} & \rev{\textbf{.717}} \\
\midrule
Joint CE (control) & .780 & .648 & .733 & .646 \\
Joint Focal & \rev{\textbf{.785}} & \rev{\textbf{.664}} & \rev{\textbf{.735}} & \rev{\textbf{.664}} \\
Joint Dice & .723 & .523 & .686 & .521 \\
Joint Focal-Dice & .723 & .521 & .685 & .519 \\
\bottomrule
\end{tabular}
\caption{\rev{Corpus-averaged F1, five folds per corpus and 11 corpora per
language. CE controls are separate reruns, kept distinct from the main Joint
results.}}
\label{tab:bilingual}
\end{revision}
\end{table}

\subsection{\rev{Pipeline gains are associated with lower type frequency}}
\label{sec:typelevel}

\begin{figure*}[t]
\centering
\includegraphics[width=\textwidth]{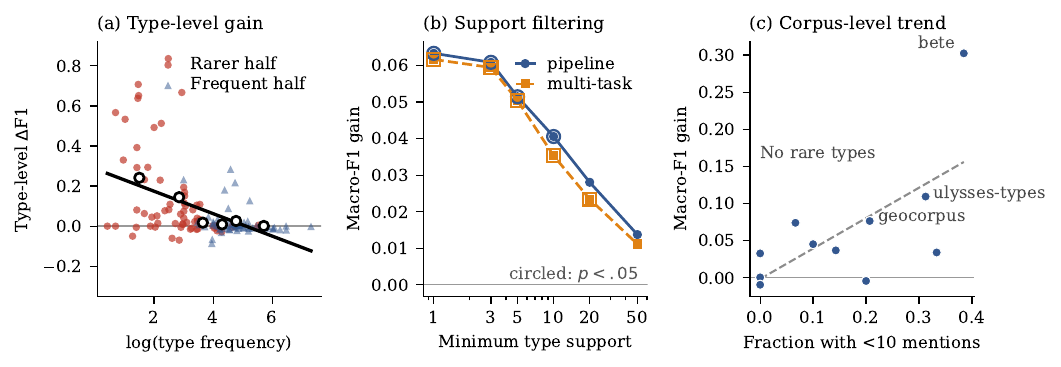}
\caption{\rev{Portuguese type-frequency analyses. (a) Per-type F1 gain versus
type frequency; points are corpus--type pairs, and the line is the
within-corpus fit. (b) Macro-F1 gain as the minimum type-frequency threshold
increases. (c) Corpus-level gain versus the proportion of rare types.}}
\label{fig:typelevel}
\end{figure*}

\begin{revision}

In Portuguese, less frequent types tend to gain more
(Figure~\ref{fig:typelevel}a). The association remains negative when comparing
types within the same corpus and under alternative uncertainty estimates.
Splitting each corpus's inventory at its median frequency makes the
magnitude easier to interpret: the rarer half gains about twelve F1 points
on average, compared with about two for the frequent half.
Appendix~\ref{app:robust} provides the estimates and sensitivity checks.

The Portuguese robustness analyses help locate this effect.
As types below higher minimum-frequency thresholds are excluded, the
macro-F1 advantage diminishes (Figure~\ref{fig:typelevel}b). Removing Bete,
the corpus with the largest gain, still leaves a significant Pipeline
macro-F1 improvement. The negative frequency association also remains
when Bete and the rarest types are excluded together. At the corpus level, collections with
more rare types tend to show larger improvements
(Figure~\ref{fig:typelevel}c). These checks connect the type-level
association to changes in corpus-level performance.

The English analysis also links larger Pipeline gains to lower type
frequency. Its uncertainty interval excludes zero, supporting the same
direction of association in both collections.
Appendix~\ref{app:robust} reports the English estimate alongside the
Portuguese estimate and its additional sensitivity analyses.
\end{revision}

\subsection{\rev{Capacity and objective controls}}
\label{sec:capacity}
\label{sec:loss-controls}

\begin{revision}
The single-encoder contrast H4 complements the two-stage contrast H1.
Multi-task obtains macro-F1 gains similar to Pipeline in both language
collections. It combines a single encoder with separate boundary
and typing heads, using fewer output-head parameters than Joint.
In Portuguese, its gains also diminish as rare types are excluded
(Figure~\ref{fig:typelevel}b), linking this control to the main
type-level pattern.

The loss controls examine an alternative way to address type imbalance
(Table~\ref{tab:bilingual}). Focal improves Joint's mean macro-F1, while
Dice and Focal-Dice lower it. Both factored models retain higher mean
macro-F1 than the tested Joint objectives under the reported settings.
The loss comparison uses the mean scores in the table; the H1--H4 tests
refer to the four core systems.

\end{revision}

\subsection{\rev{Stage-level diagnostics and the oracle approximation}}
\label{sec:oracle}

\begin{figure*}[t]
\centering
\includegraphics[width=\textwidth]{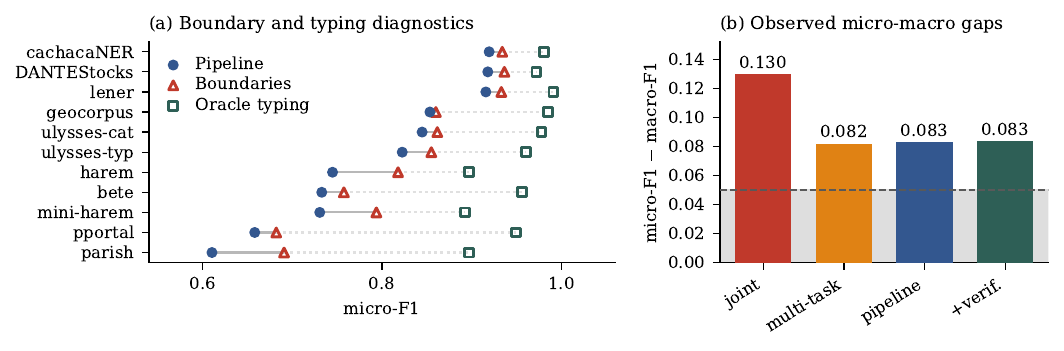}
\caption{\rev{Portuguese boundary and typing diagnostics.
(a) Pipeline, boundary-only extraction and oracle-span typing micro-F1.
(b) Observed micro--macro gaps; the dashed line marks the oracle gap ($.050$).
Scores describe the trained models.}}
\label{fig:oracle}
\end{figure*}

\begin{revision}
The Portuguese oracle analysis examines typing after boundary errors are
removed. With gold spans, the typing model scores higher than the boundary
detector on every corpus (Figure~\ref{fig:oracle}a), motivating boundary
recovery as a target for improvement. Figure~\ref{fig:oracle}b asks whether
the micro--macro gap also disappears when boundaries are supplied. The gap
becomes smaller but remains positive: the classifier still scores lower
when every entity type receives equal weight.

\label{sec:decomp-results}
The English Pipeline diagnostics use the same predictions and reference
entities for both stages. They reproduce the count identity in
Eq.~\ref{eq:decomposition}. Substituting oracle accuracy slightly
underestimates the observed score, indicating that recovered entities are
easier to type in these runs. Appendix~\ref{app:oracle} reports the checks
for both expressions and the stage-level diagnostic definitions.

\end{revision}

\Needspace{7\baselineskip}
\subsection{\rev{Span verification and boundary-sensitive errors}}
\label{sec:veto}
\label{sec:partial}

\begin{revision}
The verification comparison H2 shows improvements in both mean micro-
and macro-F1 over Pipeline in Portuguese and English. In Portuguese, the
gain is about 1.4 F1 points on each metric, with micro-F1 improving on every
corpus. The Portuguese H3 comparison also gives significant gains over
Joint on both metrics. The complementary English results also show higher
mean F1 after verification, with micro-F1 improving on all but one
corpus. The primary comparisons and their
uncertainty estimates are reported in Tables~\ref{tab:primary}
and~\ref{app:tab:primary-detail}.

In Portuguese, lower extractor F1 is associated with larger verification
gains when comparing folds within the same corpus. The corresponding
English association is not significant. Appendix~\ref{app:oracle}
provides both estimates and the supporting Portuguese analyses.

The English diagnostics examine boundary errors using partial-match and
token-level scores alongside strict entity matching
(Table~\ref{tab:partial}). They use the three factored systems whose saved
diagnostic predictions reproduce the primary strict scores, as detailed
in Appendix~\ref{app:oracle}. The verified pipeline has the highest mean
span-based scores among the factored models, while Multi-task has the
highest typed-token score. These measures describe different aspects of
the predictions and complement the strict evaluation.

The error counts connect verification's higher mean F1 to a change in
error composition: fewer spurious spans and more missed reference entities.
Examining these two outcomes makes the precision--recall trade-off visible
alongside the aggregate improvement. Appendix~\ref{app:oracle} gives the
counts and diagnostic definitions.
\end{revision}

\begin{table}[t]
\begin{revision}
\centering
\small
\setlength{\tabcolsep}{4pt}
\begin{tabular}{@{}lrrrr@{}}
\toprule
System & Strict & Overlap & IoU & Token \\
\midrule
Multi-task & .754 & .821 & .805 & \rev{\textbf{.822}} \\
Pipeline & .755 & .820 & .803 & .819 \\
+Verif. & \rev{\textbf{.763}} & \rev{\textbf{.826}} & \rev{\textbf{.811}} & .821 \\
\bottomrule
\end{tabular}
\caption{\rev{English diagnostic F1, averaged over five folds and then 11
corpora.}}
\label{tab:partial}
\end{revision}
\end{table}

\Needspace{6\baselineskip}
\section{Discussion}

\begin{revision}
The Portuguese study links factorization to higher macro-F1 and larger
Pipeline gains for less frequent entity types. The complementary English
evaluation shows the same pattern in a second language collection. This pattern is relevant
to applications that need to recognize a broad range of entity types,
including those that contribute little to pooled scores. Reporting both
micro- and macro-F1 makes these differences visible.

The model controls connect this finding to practical design choices.
Multi-task obtains gains similar to Pipeline while retaining one encoder,
and both factored models have higher mean macro-F1 than the tested Joint
loss controls. Separating the outputs therefore offers an alternative to
changing the loss alone. It also provides distinct boundary and typing
predictions that can be examined during system development.

Stage-level analysis makes the consequences of an intervention easier to
follow. Verification raises mean F1 in both collections, accompanied in
English by fewer spurious spans and more missed entities. The comparison
between recovered and oracle spans similarly shows how typing performance
depends on the entities presented to the classifier. These analyses link
the aggregate findings to concrete errors and to the trade-offs involved
in accepting or rejecting proposed spans.

\end{revision}

\section{Conclusion}

How an NER label space is organized is a modeling decision in its own right.
\begin{revision}
In the main Portuguese evaluation, both factored models improve macro-F1
by about six points over Joint. The complementary English evaluation
reproduces this pattern. Larger Pipeline gains in both collections are
associated with lower type frequency, and the single-encoder model
reproduces the macro-F1 pattern. These findings support evaluating
label-space choices across the entity inventory, alongside pooled micro-F1.

Separating the stages also helps interpret and improve the pipeline.
The relation between extraction and typing clarifies the role of oracle
evaluation, while verification illustrates both the benefits and the costs
of rejecting proposed spans. Reporting these stage-level results together
with micro- and macro-F1 gives a fuller account of where a model helps and
where it introduces new errors.
\end{revision}


\section*{Limitations}
\label{sec:limitations}

\begin{revision}
The Portuguese study and complementary English evaluation use different
corpora, annotation inventories and encoders. They assess the pattern
within each collection rather than
isolate language difficulty. Several resources also share their origins:
Portuguese includes HAREM and Ulysses variants, and English includes five
CrossNER domains. The effective independence of the corpus observations
is therefore limited by these related resources.

Sentence-level partitions may share document context between training and
test. The English evaluation uses reconstructed cross-validation folds
and a MedMentions sample; AjMC excludes four types that cannot meet split
coverage, overlapping mentions are flattened, and HIMERA sentences with
discontinuous mentions are excluded. These choices affect comparability
with published scores on official benchmark splits. A single seed per
fold captures partition variation but not the full variation from
initialization.

The saved Portuguese metrics count different reference entities on some
folds. Joint counts match the entities within the input window, while
Pipeline counts include the complete reference sequences; extraction
counts also differ on some folds. This evaluation-coverage discrepancy
limits the system comparisons and prevents an exact allocation of errors
between stages from those outputs. Recomputing the metrics against a
common complete reference is needed to resolve it. The exact English
decomposition check uses aligned predictions and a common reference set.

The controls assess encoder capacity and selected loss functions, while
pooling, prediction units and loss weighting also vary between systems.
They therefore do not isolate a causal effect of label-space size alone.
Loss-control scores are descriptive: significance against Focal was not
tested, and objectives were not tuned independently. Alternative Pipeline
backbones also lack matching Joint controls. Oracle scores characterize
the trained typing models and do not define a universal upper bound.

The frequency analyses use reference counts from test reports rather than
direct measures of training exposure, and estimates for very rare types
can be noisy. Their associations summarize patterns across types and
corpora rather than identify a causal mechanism or imply uniform gains.
Non-significant micro-F1 comparisons do not establish equivalence.
Similarly, separate tests of verification slopes in each language do not
test whether those slopes differ from one another.

\end{revision}

\section*{Ethical Considerations}

This work uses only pre-existing, publicly released academic datasets. We
collected no new data, performed no annotation with human participants or
crowdworkers, and conducted no user studies. The corpora cover a range of
publicly available sources, including institutional records, historical
documents, and public-domain texts. We use these resources according to their
respective release conditions and cite the original dataset publications in
\S\ref{sec:setup}.

Our experiments involve automatic processing of textual data and do not
introduce additional personal data collection or deployment on real users.
Nevertheless, NER systems may inherit biases present in their training
resources, including uneven representation of entity types and domains. Since
our analysis focuses on model behaviour under controlled benchmark
conditions, we do not claim that improvements in benchmark performance imply
fairness or suitability for all downstream applications.

We report the full training protocol, evaluation metrics, and statistical
analysis procedure in \S\ref{sec:setup}. All systems use the same evaluation
partitions and training settings unless explicitly stated otherwise. Additional
implementation details, including sequence length, special token handling,
verification sampling, and random seeds, are provided together with the
experimental configuration.

\rev{AI assistants were used to support code development, debugging,
and manuscript writing and revision. The authors reviewed and validated
the generated content and remain fully responsible for the methodology,
experimental results, interpretations, and final manuscript.}

\section*{Acknowledgments}
The authors would like to acknowledge Petrobras and the Brazilian National Agency of Petroleum, Natural Gas and Biofuels (ANP) for their financial support of the project SAGA2 through cooperation agreement No. 0050.0131292.25.9 (SIGITEC 2024/00163–1).  The research group is also supported by CAPES Finance Code 001 and CNPq, the Brazilian Research Council.

\bibliography{custom}

\appendix

\section{\rev{Portuguese: all seven system settings}}
\label{app:systems}

\begin{revision}
Tables~\ref{app:tab:sysmicro} and~\ref{app:tab:sysmacro} give the Portuguese
scores for all seven system settings. The first block compares the five
BERTimbau-base systems, and the second reports Pipeline with alternative
encoders. This layout connects the main comparisons to QA-NER and the
additional backbone settings.

The strongest setting varies across corpora. Joint leads on both metrics
for LeNER, while Multi-task has the highest macro-F1 among the base-encoder
systems on Ulysses categories. QA-NER also illustrates the difference
between the metrics: its corpus-averaged micro-F1 is lower than Joint's,
while its macro-F1 is higher. The tables show where these aggregate
patterns are shared across corpora and where individual resources differ.
\end{revision}

\begin{table*}[t]
\centering
\small
\setlength{\tabcolsep}{4pt}
\begin{tabular*}{\textwidth}{@{\extracolsep{\fill}}lrrrrr@{\hspace{10pt}}rr@{}}
\toprule
\multirow{2}{*}{Corpus} & \multicolumn{5}{c}{\rev{BERTimbau-base}} & \multicolumn{2}{c}{\rev{Pipeline: other encoders}} \\
\cmidrule(lr){2-6}\cmidrule(lr){7-8}
& Joint & QA-NER & Multi-task & Pipeline & \rev{\shortstack{Pipeline\\+ verif.}} & \rev{\shortstack{XLM-R\\base}} & \rev{\shortstack{BERTimbau\\large}} \\
\midrule
bete & .546 & \rev{\textbf{.755}} & .685 & .733 & .746 & .694 & \textbf{.775} \\
cachacaNER & .922 & .897 & .920 & .919 & \rev{\textbf{.926}} & .915 & \textbf{.928} \\
DANTEStocks & .918 & .914 & .917 & .918 & \textbf{.922} & .917 & \rev{\textbf{.920}} \\
geocorpus & .843 & .756 & .862 & .853 & \rev{\textbf{.864}} & .854 & \textbf{.873} \\
harem\_cat. & .737 & .707 & .741 & .745 & \rev{\textbf{.763}} & .740 & \textbf{.774} \\
lener & \textbf{.927} & .923 & .909 & .916 & .922 & .916 & \rev{\textbf{.922}} \\
mini\_harem\_cat. & .735 & .702 & .743 & .730 & \rev{\textbf{.749}} & .722 & \textbf{.766} \\
parish\_mem. & .599 & .564 & .604 & .610 & \rev{\textbf{.632}} & .603 & \textbf{.636} \\
pportal-ner & .674 & .665 & .648 & .658 & \textbf{.675} & .658 & \rev{\textbf{.670}} \\
ulysses\_cat. & .849 & .848 & .857 & .845 & \textbf{.864} & .849 & \rev{\textbf{.852}} \\
ulysses\_types & .818 & .766 & .833 & .822 & \rev{\textbf{.845}} & .832 & \textbf{.849} \\
\midrule
Mean & .779 & .773 & .793 & .795 & \rev{\textbf{.810}} & .791 & \textbf{.815} \\
\bottomrule
\end{tabular*}

\caption{\rev{Portuguese micro-F1 by corpus, averaged over
five folds.}}
\label{app:tab:sysmicro}
\end{table*}

\begin{table*}[t]
\centering
\small
\setlength{\tabcolsep}{4pt}
\begin{tabular*}{\textwidth}{@{\extracolsep{\fill}}lrrrrr@{\hspace{10pt}}rr@{}}
\toprule
\multirow{2}{*}{Corpus} & \multicolumn{5}{c}{\rev{BERTimbau-base}} & \multicolumn{2}{c}{\rev{Pipeline: other encoders}} \\
\cmidrule(lr){2-6}\cmidrule(lr){7-8}
& Joint & QA-NER & Multi-task & Pipeline & \rev{\shortstack{Pipeline\\+ verif.}} & \rev{\shortstack{XLM-R\\base}} & \rev{\shortstack{BERTimbau\\large}} \\
\midrule
bete & .250 & \rev{\textbf{.562}} & .488 & .552 & .555 & .533 & \textbf{.649} \\
cachacaNER & .906 & .872 & .906 & .906 & \rev{\textbf{.912}} & .901 & \textbf{.913} \\
DANTEStocks & .653 & .675 & .676 & .687 & \rev{\textbf{.693}} & .674 & \textbf{.702} \\
geocorpus & .751 & .709 & \rev{\textbf{.845}} & .827 & .837 & .831 & \textbf{.849} \\
harem\_cat. & .598 & .569 & .648 & .643 & \rev{\textbf{.663}} & .637 & \textbf{.685} \\
lener & \textbf{.925} & .921 & .908 & .916 & .921 & .915 & \rev{\textbf{.921}} \\
mini\_harem\_cat. & .577 & .536 & .578 & .572 & \rev{\textbf{.595}} & .580 & \textbf{.624} \\
parish\_mem. & .520 & .511 & .593 & .594 & \rev{\textbf{.616}} & .585 & \textbf{.624} \\
pportal-ner & .592 & .638 & .616 & .625 & \rev{\textbf{.639}} & .632 & \textbf{.653} \\
ulysses\_cat. & .751 & .785 & \textbf{.809} & .788 & .807 & .793 & \rev{\textbf{.798}} \\
ulysses\_types & .617 & .669 & \rev{\textbf{.751}} & .726 & .749 & .716 & \textbf{.779} \\
\midrule
Mean & .649 & .677 & .711 & .712 & \rev{\textbf{.726}} & .709 & \textbf{.745} \\
\bottomrule
\end{tabular*}

\caption{\rev{Portuguese macro-F1 by corpus, averaged over
five folds.}}
\label{app:tab:sysmacro}
\end{table*}

\begin{revision}
\section{English Per-Corpus Results}
\label{app:english}
Table~\ref{tab:english-corpora} reports the four core systems on each English
corpus, averaging over five folds. The rows use the shared cross-validation
protocol in \S\ref{sec:protocol}, with each CrossNER domain reported
separately alongside the other resources.

The corpus-level scores make the variation behind the mean visible.
Joint has the highest micro-F1 on AjMC and CleanCoNLL, while the factored
models have higher macro-F1 than Joint in each CrossNER domain. These
differences help interpret the complementary evaluation alongside the
Portuguese results.

\end{revision}

\begin{table*}[t]
\begin{revision}
\centering
\small
\setlength{\tabcolsep}{4pt}
\begin{tabular}{@{}lrrrr@{\hskip 12pt}rrrr@{}}
\toprule
& \multicolumn{4}{c}{micro-F1} & \multicolumn{4}{c}{macro-F1} \\
\cmidrule(r){2-5}\cmidrule(l){6-9}
Corpus & Joint & Multi-task & Pipeline & +Verif. & Joint & Multi-task & Pipeline & +Verif. \\
\midrule
AjMC (EN) & \textbf{0.823} & 0.807 & 0.795 & 0.808 & 0.595 & \textbf{0.661} & 0.634 & 0.658 \\
CleanCoNLL & \textbf{0.960} & 0.957 & 0.959 & 0.959 & \textbf{0.956} & 0.952 & 0.955 & 0.955 \\
CrossNER AI & 0.676 & 0.735 & 0.743 & \textbf{0.752} & 0.666 & 0.756 & 0.766 & \textbf{0.772} \\
CrossNER literature & 0.697 & 0.752 & \textbf{0.775} & 0.772 & 0.660 & 0.726 & 0.754 & \textbf{0.755} \\
CrossNER music & 0.787 & 0.826 & 0.835 & \textbf{0.844} & 0.684 & 0.765 & 0.778 & \textbf{0.790} \\
CrossNER politics & 0.842 & 0.853 & 0.857 & \textbf{0.858} & 0.802 & 0.816 & 0.823 & \textbf{0.826} \\
CrossNER science & 0.732 & 0.765 & 0.772 & \textbf{0.780} & 0.646 & 0.727 & 0.739 & \textbf{0.750} \\
HIMERA & 0.776 & \textbf{0.781} & 0.765 & \textbf{0.781} & 0.776 & 0.781 & 0.766 & \textbf{0.782} \\
HIPE-2020 (EN) & 0.598 & 0.608 & 0.601 & \textbf{0.619} & 0.413 & \textbf{0.502} & 0.481 & 0.495 \\
MedMentions (sample) & 0.567 & 0.603 & 0.611 & \textbf{0.624} & 0.405 & 0.558 & 0.580 & \textbf{0.591} \\
WNUT-17 & 0.600 & \textbf{0.606} & 0.593 & 0.599 & 0.501 & \textbf{0.513} & 0.505 & 0.509 \\
\midrule
Mean & 0.733 & 0.754 & 0.755 & \textbf{0.763} & 0.646 & 0.705 & 0.707 & \textbf{0.717} \\
\bottomrule
\end{tabular}
\caption{\rev{English corpus-level results under the repartitioned sentence-level
CV protocol.}}
\label{tab:english-corpora}
\end{revision}
\end{table*}

\section{\rev{Portuguese auxiliary stage analyses}}
\label{app:aux}

\begin{revision}
The auxiliary Portuguese experiments examine how the two stages can be
reused and what information they need. Boundary transfer tests reuse across
corpora with different type inventories; the input ablations examine how
the typing model identifies and classifies a supplied entity.
\end{revision}

\subsection{\rev{Boundary transfer across corpora}}
\label{app:transfer}

\begin{revision}
Type-independent boundary outputs allow transfer without mapping the
source entity types to the target inventory. Table~\ref{app:tab:transfer}
reports an extractor trained on the other ten corpora and tested on the
remaining one. The Ulysses variants share source texts and appear in each
other's training union, so their high retention does not demonstrate
transfer to unseen material.

After excluding those two cases, median retention is about 60\% of in-domain
boundary F1. Specialized resources such as GeoCorpus and Bete retain less,
while some related resources retain more. The correlation with training-set
size is not significant. The table documents the variation across
resources and their in-domain reference scores.

\end{revision}

\begin{table}[!htbp]
\centering
\small
\setlength{\tabcolsep}{3.5pt}
\begin{tabular}{@{}lrrr@{}}
\toprule
\rev{Corpus} & \rev{\shortstack{Transfer\\F1}} & \rev{\shortstack{In-domain\\F1}} & \rev{\shortstack{Retention\\(\%)}} \\
\midrule
ulysses\_types\rev{$^{\dagger}$} & .900 & .855 & 105.3 \\
ulysses\_cat.\rev{$^{\dagger}$} & .895 & .862 & 103.9 \\
mini\_harem\_cat. & .687 & .794 & 86.6 \\
harem\_cat. & .665 & .818 & 81.3 \\
pportal-ner & .483 & .682 & 70.8 \\
lener & .611 & .933 & 65.5 \\
parish\_mem. & .412 & .691 & 59.6 \\
cachacaNER & .514 & .934 & 55.0 \\
DANTEStocks & .456 & .936 & 48.7 \\
geocorpus & .149 & .860 & 17.3 \\
bete & .033 & .757 & 4.4 \\
\midrule
Median & .514 & .855 & 65.5 \\
\bottomrule
\end{tabular}

\caption{\rev{Portuguese boundary transfer, training on
the other ten corpora. Retention is transferred F1 as a percentage of
in-domain F1. $\dagger$ The Ulysses variants share source texts with a corpus
in the training union; these cases are discussed in \S\ref{app:transfer}.}}
\label{app:tab:transfer}
\end{table}

\subsection{\rev{Typing inputs under oracle boundaries}}
\label{app:ablation}

\begin{revision}
The typing model receives sentence context, markers locating the target
span, and its surface form appended after \texttt{[SEP]}. To examine the
role of these inputs, we retrain the classifier under the five conditions
in Table~\ref{tab:ablation}, supplying gold boundaries throughout.
The markers and appended term offer two ways to identify the entity
being classified.

Either target cue preserves most of the full-input accuracy. Removing both
produces a much larger reduction, showing the importance of identifying
which span is being queried. Removing sentence context also lowers mean
accuracy, with the size of this change varying across corpora.
The corrected tests in the final row accompany the per-corpus scores,
keeping the average comparison and its variation together.
\end{revision}

\begin{table*}[t]
\centering
\small
\setlength{\tabcolsep}{6pt}
\begin{tabular*}{\textwidth}{@{\extracolsep{\fill}}lrrrrr@{}}
\toprule
\multirow{2}{*}{Corpus} & \multicolumn{3}{c}{\rev{Context and target cue}} & \multicolumn{1}{c}{\rev{\shortstack{Without\\context}}} & \multicolumn{1}{c}{\rev{\shortstack{Without\\target cue}}} \\
\cmidrule(lr){2-4}\cmidrule(lr){5-5}\cmidrule(lr){6-6}
& \rev{\shortstack{Full\\input}} & \rev{\shortstack{Context\\+ term}} & \rev{\shortstack{Context\\+ markers}} & \rev{\shortstack{Term\\only}} & \rev{\shortstack{Context\\only}} \\
\midrule
bete & \rev{\textbf{.955}} & .951 & .939 & .910 & .603 \\
cachacaNER & .980 & .979 & \rev{\textbf{.981}} & .933 & .537 \\
DANTEStocks & \rev{\textbf{.972}} & \rev{\textbf{.972}} & .971 & .966 & .535 \\
geocorpus & .985 & \rev{\textbf{.986}} & .978 & .984 & .589 \\
harem\_cat. & \rev{\textbf{.897}} & .895 & .893 & .820 & .633 \\
lener & \rev{\textbf{.992}} & .991 & .980 & .979 & .613 \\
mini\_harem\_cat. & \rev{\textbf{.890}} & .888 & \rev{\textbf{.890}} & .823 & .646 \\
parish\_mem. & \rev{\textbf{.899}} & .894 & .851 & .839 & .492 \\
pportal-ner & \rev{\textbf{.952}} & .948 & .944 & .934 & .811 \\
ulysses\_cat. & \rev{\textbf{.980}} & .975 & .973 & .961 & .698 \\
ulysses\_types & .961 & \rev{\textbf{.962}} & .951 & .941 & .582 \\
\midrule
Mean & \rev{\textbf{.951}} & .949 & .941 & .917 & .613 \\
\midrule
\rev{$p_{\mathrm{Holm}}$ vs.\ full} & --- & .014 & .003 & .001 & .001 \\
\bottomrule
\end{tabular*}

\caption{\rev{Portuguese typing accuracy with gold entity boundaries,
averaged over five folds.}}
\label{tab:ablation}
\label{app:tab:ablation}
\end{table*}

\section{\rev{Stage-level diagnostic details}}
\label{app:oracle}

\begin{revision}
The exact decomposition uses counts from one common reference set and the
same proposals before and after typing. Let $g$ be the number of reference
entities, $p$ the number of proposals, $m$ the proposals with exact reference
boundaries, and $c$ those also assigned the correct type. Boundary micro-F1
is $2m/(p+g)$ and typing accuracy on recovered entities is $c/m$, giving
\[
\frac{c}{m}\,\frac{2m}{p+g}=\frac{2c}{p+g}
=F1^{\mathrm{micro}}_{\mathrm{pipeline}}.
\]
If no reference boundaries are recovered, typed micro-F1 is zero.
The identity applies when typing preserves the proposals; verification
changes them and therefore requires counts from the retained set.

Table~\ref{app:tab:oracle} reports the Portuguese scores underlying
Figure~\ref{fig:oracle}. The residual records the difference between
observed Pipeline F1 and the product of the reported extraction and oracle
scores. The evaluation coverage of these outputs is documented in
\S\ref{sec:limitations}.

The English Pipeline checks use a common reference and reproduce the
primary strict scores. Table~\ref{app:tab:decomposition-check} separates the
numerical identity check from the error introduced by substituting oracle
accuracy. The positive mean residual and accuracy difference indicate
that recovered entities are easier to type in these runs. This explains
why the oracle product falls below observed Pipeline F1, even though the
count identity holds.

For the boundary diagnostics, overlap scoring gives credit for same-type
partial matches under a one-to-one alignment, with each prediction
matched to at most one reference entity. The stricter overlap measure requires span
intersection-over-union of at least $.5$, while typed-token F1 removes BIO
prefixes and compares entity types at the token level. Together, these
measures describe boundary and token errors alongside strict matching.

The English diagnostics include the three factored systems whose saved
predictions reproduce their primary scores. Joint is excluded because its
diagnostic outputs do not reproduce those scores. The pooled error counts
in Table~\ref{app:tab:verification-errors} describe verification's
precision--recall trade-off. They pool counts across all folds, so their
weighting reflects the size of each corpus.

Table~\ref{app:tab:verification-association} reports the within-corpus
association between extractor F1 and verification gain. In Portuguese, the
between-corpus slope is $-.049$, while the aggregate correlations are
$r=-.67$ and Spearman $\rho=-.57$ ($p=.07$). The within-corpus analysis
therefore provides stronger evidence for the Portuguese association than
the aggregate trend. Both language-specific estimates are shown in the
table for comparison.
\end{revision}

\begin{table*}[t]
\centering
\small
\setlength{\tabcolsep}{4pt}
\begin{tabular}{@{}lrrrrrrr@{}}
\toprule
\multirow{2}{*}{Corpus} & \multicolumn{1}{c}{\rev{\shortstack{Boundary\\detection}}} & \multicolumn{2}{c}{\rev{Oracle typing}} & \multicolumn{1}{c}{\rev{Pipeline}} & \multicolumn{2}{c}{\rev{\shortstack{Oracle product\\(Eq.~\ref{eq:oracle-approximation})}}} & \multicolumn{1}{c}{\rev{Difference}} \\
\cmidrule(lr){2-2}\cmidrule(lr){3-4}\cmidrule(lr){5-5}\cmidrule(lr){6-7}\cmidrule(lr){8-8}
& \rev{micro-F1} & \rev{micro-F1} & \rev{macro-F1} & \rev{micro-F1} & \rev{Predicted} & \rev{Residual} & \rev{\shortstack{Oracle minus\\Pipeline}} \\
\midrule
bete & .757 & .956 & .917 & .733 & .724 & $+0.008$ & .224 \\
cachacaNER & .934 & .980 & .976 & .919 & .916 & $+0.004$ & .061 \\
DANTEStocks & .936 & .972 & .800 & .918 & .910 & $+0.008$ & .054 \\
geocorpus & .860 & .985 & .975 & .853 & .847 & $+0.006$ & .132 \\
harem\_cat. & .818 & .897 & .845 & .745 & .733 & $+0.011$ & .152 \\
lener & .933 & .991 & .988 & .916 & .925 & $-0.009$ & .075 \\
mini\_harem\_cat. & .794 & .893 & .754 & .730 & .708 & $+0.022$ & .162 \\
parish\_mem. & .691 & .897 & .885 & .610 & .619 & $-0.009$ & .286 \\
pportal-ner & .682 & .949 & .906 & .658 & .647 & $+0.011$ & .291 \\
ulysses\_cat. & .862 & .978 & .969 & .845 & .842 & $+0.002$ & .133 \\
ulysses\_types & .855 & .960 & .894 & .822 & .821 & $+0.002$ & .138 \\
\midrule
Mean & .829 & .951 & .901 & .795 & .790 & $+0.005$ & .155 \\
\bottomrule
\end{tabular}

\caption{\rev{Portuguese boundary and oracle-typing
diagnostics. Predicted is boundary micro-F1 multiplied by oracle typing
micro-F1, and residual is observed Pipeline micro-F1 minus this product.
The final column is oracle minus Pipeline micro-F1.}}
\label{app:tab:oracle}
\end{table*}

\begin{table}[!htbp]
\begin{revision}
\centering\small
\begin{tabular}{@{}lr@{}}
\toprule
English Pipeline check & Value \\
\midrule
Maximum identity error & $2.2\times10^{-16}$ \\
Oracle approximation: mean absolute error & $.0136$ \\
Mean observed minus oracle product & $+.0135$ \\
Mean $A_M-A_G$ & $+.0182$ \\
\bottomrule
\end{tabular}
\caption{\rev{English decomposition checks across 55 folds. All quantities use
the same Pipeline proposals and complete reference sequences.}}
\label{app:tab:decomposition-check}
\end{revision}
\end{table}

\begin{table}[!htbp]
\begin{revision}
\centering\small
\begin{tabular}{@{}lrr@{}}
\toprule
English error count & Pipeline & +Verif. \\
\midrule
Spurious spans & 6,346 & \rev{\textbf{5,032}} \\
Completely missed entities & \rev{\textbf{4,241}} & 4,670 \\
\bottomrule
\end{tabular}
\caption{\rev{Pooled English error counts
across 55 test folds. Bold marks the lower count in each row. Verification
reduces spurious spans while increasing completely missed entities.}}
\label{app:tab:verification-errors}
\end{revision}
\end{table}

\begin{table}[!htbp]
\begin{revision}
\centering\small
\begin{tabular}{@{}lrr@{}}
\toprule
Collection & Within-corpus slope & $p$ \\
\midrule
Portuguese & $-.175$ & \rev{\textbf{.0002}} \\
English & $-.018$ & .81 \\
\bottomrule
\end{tabular}
\caption{\rev{Within-corpus association
between extractor F1 and verification gain. Bold marks uncorrected
exploratory $p<.05$. Tests are performed separately for each language.}}
\label{app:tab:verification-association}
\end{revision}
\end{table}

\section{\rev{Supplementary evaluation details}}
\label{app:evaluation-details}

\begin{revision}
Both language collections use the same partitioning design. Exact sentence
duplicates are removed within each corpus before reserving a 10\% holdout.
Five multilabel-stratified folds are constructed from the remainder, with
10\% of each fold's training portion reserved for development. The holdout
is excluded from model selection and the reported cross-validation scores.
The English corpora are repartitioned under this design in place of their
official benchmark splits.

The plain typing classifier is trained on gold entity spans. For
verification, the random sampler targets one non-entity negative per gold
mention and at least one per sentence. Negative spans avoid gold entities
and use their lengths; in entity-free sentences, the candidate lengths are
one or two words. These examples train the additional \texttt{NULL} class
used to reject predicted spans.

The Joint loss controls use the same five folds for each corpus in each
language, giving 440 runs across the four objectives. Focal uses
$\gamma=2$ without class weights. Dice uses smoothing 1 and a squared
denominator, while Focal-Dice applies dynamic modulation with $\alpha=.01$.
The cross-entropy control is a separate run and is kept distinct from the
primary Joint results.

\rev{Experiments used a local NVIDIA GeForce RTX 4060 with 8 GB of GPU
memory and GPU-cluster resources, including an NVIDIA A2. The Portuguese
experimental sweep required approximately 96 GPU-hours; a consolidated
budget covering all experiments is not available. }

Table~\ref{app:tab:primary-detail} gives the full estimates for the four
primary comparisons in each language and metric. Confidence intervals
summarize paired mean differences across corpora, whereas Wilcoxon tests
use paired ranks. Holm correction is applied separately to each family
of four comparisons. The table places the estimated gains, uncertainty
intervals and paired tests together for each comparison.
\end{revision}

\begin{table*}[t]
\begin{revision}
\centering\small
\setlength{\tabcolsep}{5pt}
\begin{tabular}{@{}lllrlrr@{}}
\toprule
Collection & Metric & Comparison & $\Delta$ & 95\% CI & W/L & $p_{\mathrm{Holm}}$ \\
\midrule
Portuguese & Micro & H1: Pipeline $-$ Joint & $+0.017$ & $[-0.004,+0.053]$ & 6/5 & 0.8311 \\
Portuguese & Micro & H2: +Verif. $-$ Pipeline & $+0.014$ & $[+0.011,+0.018]$ & 11/0 & \textbf{0.0039} \\
Portuguese & Micro & H3: +Verif. $-$ Joint & $+0.031$ & $[+0.009,+0.067]$ & 10/1 & \textbf{0.0205} \\
Portuguese & Micro & H4: Multi-task $-$ Joint & $+0.014$ & $[-0.005,+0.042]$ & 7/4 & 0.6406 \\
\addlinespace[3pt]
Portuguese & Macro & H1: Pipeline $-$ Joint & $+0.063$ & $[+0.023,+0.119]$ & 9/2 & \textbf{0.0098} \\
Portuguese & Macro & H2: +Verif. $-$ Pipeline & $+0.014$ & $[+0.009,+0.018]$ & 11/0 & \textbf{0.0039} \\
Portuguese & Macro & H3: +Verif. $-$ Joint & $+0.077$ & $[+0.037,+0.132]$ & 10/1 & \textbf{0.0059} \\
Portuguese & Macro & H4: Multi-task $-$ Joint & $+0.062$ & $[+0.025,+0.107]$ & 10/1 & \textbf{0.0098} \\
\addlinespace[3pt]
English & Micro & H1: Pipeline $-$ Joint & $+0.022$ & $[+0.003,+0.042]$ & 7/4 & 0.1016 \\
English & Micro & H2: +Verif. $-$ Pipeline & $+0.008$ & $[+0.005,+0.012]$ & 10/1 & \textbf{0.0195} \\
English & Micro & H3: +Verif. $-$ Joint & $+0.031$ & $[+0.013,+0.049]$ & 8/3 & 0.0557 \\
English & Micro & H4: Multi-task $-$ Joint & $+0.021$ & $[+0.008,+0.035]$ & 9/2 & 0.0557 \\
\addlinespace[3pt]
English & Macro & H1: Pipeline $-$ Joint & $+0.062$ & $[+0.031,+0.094]$ & 9/2 & \textbf{0.0068} \\
English & Macro & H2: +Verif. $-$ Pipeline & $+0.009$ & $[+0.005,+0.014]$ & 11/0 & \textbf{0.0039} \\
English & Macro & H3: +Verif. $-$ Joint & $+0.071$ & $[+0.040,+0.104]$ & 10/1 & \textbf{0.0059} \\
English & Macro & H4: Multi-task $-$ Joint & $+0.059$ & $[+0.033,+0.087]$ & 10/1 & \textbf{0.0059} \\
\bottomrule
\end{tabular}
\caption{\rev{Primary comparisons using eleven paired corpus means per language.
Differences and intervals use the 0--1 F1 scale; W/L counts corpus wins and
losses, and bold marks Holm-corrected $p<.05$. H1--H4 use the definitions
in \S\ref{sec:stats}.}}
\label{app:tab:primary-detail}
\end{revision}
\end{table*}

\section{All pairwise contrasts}
\label{app:pairwise}

The main text reports \rev{the four planned primary contrasts}. For
completeness, Table~\ref{app:tab:pairwise} reports all 21 pairwise
comparisons among the seven systems on micro-F1, corrected using Holm's
procedure over the full family.

\rev{The Joint, Multi-task and Pipeline contrasts do not survive correction
in this exploratory family, consistent with the primary micro-F1 results
in \S\ref{sec:main}. The significant comparisons involve verification or
one of the alternative encoder settings.}

\begin{table*}[t]
\centering
\small
\setlength{\tabcolsep}{5pt}
\begin{tabular}{@{}lrlrrr@{}}
\toprule
\rev{Comparison} & $\Delta$ & 95\% CI & W/L & \rev{$p_{\mathrm{raw}}$} & $p_{\text{Holm}}$ \\
\midrule
QA-NER $-$ Pipe.\ BERT-lg & $-0.043$ & [$-$.066, $-$.021] & 1/10 & 0.0020 & \textbf{0.0312} \\
Pipe.$+$verif. $-$ QA-NER & $+0.037$ & [.017, .059] & 9/2 & 0.0068 & 0.0957 \\
Joint $-$ Pipe.\ BERT-lg & $-0.036$ & [$-$.078, $-$.010] & 2/9 & 0.0137 & 0.1641 \\
Joint $-$ Pipe.$+$verif. & $-0.031$ & [$-$.067, $-$.009] & 1/10 & 0.0068 & 0.0957 \\
Pipe.\ XLM-R $-$ Pipe.\ BERT-lg & $-0.024$ & [$-$.038, $-$.013] & 0/11 & 0.0010 & \textbf{0.0205} \\
Pipeline $-$ QA-NER & $+0.023$ & [.004, .044] & 7/4 & 0.1230 & 1.0000 \\
Multi-task $-$ Pipe.\ BERT-lg & $-0.023$ & [$-$.039, $-$.011] & 1/10 & 0.0029 & \textbf{0.0439} \\
Multi-task $-$ QA-NER & $+0.020$ & [$-$.006, .046] & 8/3 & 0.1748 & 1.0000 \\
Pipeline $-$ Pipe.\ BERT-lg & $-0.020$ & [$-$.027, $-$.012] & 0/11 & 0.0010 & \textbf{0.0205} \\
Pipe.$+$verif. $-$ Pipe.\ XLM-R & $+0.019$ & [.012, .027] & 11/0 & 0.0010 & \textbf{0.0205} \\
QA-NER $-$ Pipe.\ XLM-R & $-0.018$ & [$-$.042, .005] & 3/8 & 0.1475 & 1.0000 \\
Pipe.$+$verif. $-$ Multi-task & $+0.017$ & [.009, .028] & 11/0 & 0.0010 & \textbf{0.0205} \\
Joint $-$ Pipeline & $-0.017$ & [$-$.053, .004] & 5/6 & 0.8311 & 1.0000 \\
Pipeline $-$ Pipe.$+$verif. & $-0.014$ & [$-$.018, $-$.011] & 0/11 & 0.0010 & \textbf{0.0205} \\
Joint $-$ Multi-task & $-0.014$ & [$-$.042, .005] & 4/7 & 0.3203 & 1.0000 \\
Joint $-$ Pipe.\ XLM-R & $-0.012$ & [$-$.041, .006] & 5/6 & 0.8984 & 1.0000 \\
Joint $-$ QA-NER & $+0.006$ & [$-$.042, .040] & 10/1 & 0.0537 & 0.5908 \\
Pipe.$+$verif. $-$ Pipe.\ BERT-lg & $-0.005$ & [$-$.012, .000] & 3/8 & 0.1748 & 1.0000 \\
Pipeline $-$ Pipe.\ XLM-R & $+0.004$ & [$-$.001, .012] & 6/5 & 0.3203 & 1.0000 \\
Pipeline $-$ Multi-task & $+0.003$ & [$-$.005, .013] & 6/5 & 0.9658 & 1.0000 \\
Multi-task $-$ Pipe.\ XLM-R & $+0.002$ & [$-$.003, .007] & 7/4 & 0.5771 & 1.0000 \\
\bottomrule
\end{tabular}

\caption{\rev{Portuguese exploratory micro-F1 comparisons
using eleven corpus means. $\Delta$ is the first system minus the second;
W/L counts its wins and losses. $p_{\mathrm{raw}}$ is the uncorrected Wilcoxon
p-value, and $p_{\mathrm{Holm}}$ adjusts over all 21 comparisons. Bold marks
$p_{\mathrm{Holm}}<.05$.}}
\label{app:tab:pairwise}
\end{table*}

\section{\rev{Type-frequency and robustness analyses}}
\label{app:robust}

\begin{revision}
The type-frequency analyses average over folds to obtain one observation
per corpus--type pair. The predictor is the fold-average logarithm of the
reference support recorded in test reports. Mixed-effects models separate
within-corpus frequency differences from differences between corpora.
Table~\ref{app:tab:frequency-detail} reports the within-corpus estimates and
type-bootstrap intervals for both languages.

The Portuguese model gives a within-corpus slope of $-.056$
(model-based 95\% CI $[-.074,-.037]$, $p=2.8\times10^{-9}$).
The rarer half of each corpus's inventory gains $.119$ F1 on average,
compared with $.023$ for the frequent half. A fold-level model accounting
for repeated measurements also gives a negative slope ($-.043$, $p<10^{-5}$),
and the between-corpus estimate is $-.072$ ($p=.019$).
The English within-corpus estimate is likewise negative. Table~\ref{app:tab:frequency-detail}
shows the estimates and uncertainty intervals for the two collections.

The remaining checks in this section use Portuguese data.
Table~\ref{app:tab:thresh} shows that the macro-F1 advantage diminishes as
low-support types are excluded, while verification retains a significant
advantage across the tested thresholds. Multi-task remains significant
through the twenty-mention threshold but not at fifty mentions.
The exploratory threshold tests are uncorrected.

Table~\ref{app:tab:loo} checks whether one corpus drives the result.
Removing Bete reduces the Pipeline macro-F1 gain from $+.063$ to $+.039$,
but the comparison remains significant ($p=.020$). Excluding Bete together
with types having fewer than ten mentions still gives a negative
within-corpus slope ($-.021$, $p<10^{-4}$). The corpus-level relationship
between the fraction of rare types and macro-F1 gain is also positive
($\rho=.64$, $p=.033$), complementing the type-level analysis.

We also check whether zero F1 scores drive the frequency association.
Excluding the eleven pairs for which either system obtains zero F1 leaves
the within-corpus estimate essentially unchanged ($-.057$,
$p=6.1\times10^{-12}$). The negative association therefore remains
after removing those observations.
\end{revision}

\begin{table}[!htbp]
\begin{revision}
\centering\small
\begin{tabular}{@{}lrrl@{}}
\toprule
Collection & Pairs & Slope & Bootstrap 95\% CI \\
\midrule
Portuguese & 137 & $-.056$ & $[-.085,-.030]$ \\
English & 117 & $-.077$ & $[-.106,-.048]$ \\
\bottomrule
\end{tabular}
\caption{\rev{Within-corpus association between type frequency and Pipeline
minus Joint F1. Pairs are fold-averaged corpus--type observations, and
intervals use a bootstrap over entity types.}}
\label{app:tab:frequency-detail}
\end{revision}
\end{table}

\begin{table}[!htbp]
\centering
\small
\setlength{\tabcolsep}{2.6pt}
\begin{tabular}{@{}lrrrrrr@{}}
\toprule
\multirow{2}{*}{\rev{\shortstack{Min. type\\support}}} & \multicolumn{2}{c}{Pipeline} & \multicolumn{2}{c}{Multi-task} & \multicolumn{2}{c}{Pipe.$+$verif.} \\
\cmidrule(lr){2-3}\cmidrule(lr){4-5}\cmidrule(lr){6-7}
& $\Delta$ & $p$ & $\Delta$ & $p$ & $\Delta$ & $p$ \\
\midrule
$\geq$1 & $+0.063$ & \textbf{0.010} & $+0.062$ & \textbf{0.005} & $+0.077$ & \textbf{0.002} \\
$\geq$3 & $+0.061$ & \textbf{0.010} & $+0.059$ & \textbf{0.005} & $+0.076$ & \textbf{0.002} \\
$\geq$5 & $+0.051$ & \textbf{0.014} & $+0.050$ & \textbf{0.005} & $+0.066$ & \textbf{0.002} \\
$\geq$10 & $+0.041$ & \textbf{0.024} & $+0.035$ & \textbf{0.010} & $+0.054$ & \textbf{0.002} \\
$\geq$20 & $+0.028$ & 0.067 & $+0.023$ & \textbf{0.024} & $+0.042$ & \textbf{0.002} \\
$\geq$50 & $+0.014$ & 0.520 & $+0.011$ & 0.898 & $+0.026$ & \textbf{0.005} \\
\bottomrule
\end{tabular}

\caption{\rev{Portuguese macro-F1 gains over Joint after
excluding types below the minimum reference-support threshold. All three
systems are compared with Joint. Bold marks uncorrected exploratory
Wilcoxon $p<.05$.}}
\label{app:tab:thresh}
\end{table}

\begin{table}[!htbp]
\centering
\small
\setlength{\tabcolsep}{4pt}
\begin{tabular}{@{}lrrr@{}}
\toprule
\rev{Corpus omitted} & $\Delta$ macro & W/L & $p$ \\
\midrule
bete & $+0.039$ & 8/2 & \rev{\textbf{0.0195}} \\
ulysses\_types & $+0.059$ & 8/2 & \rev{\textbf{0.0195}} \\
geocorpus & $+0.062$ & 8/2 & \rev{\textbf{0.0195}} \\
parish\_mem. & $+0.062$ & 8/2 & \rev{\textbf{0.0195}} \\
harem\_cat. & $+0.065$ & 8/2 & \rev{\textbf{0.0195}} \\
ulysses\_cat. & $+0.066$ & 8/2 & \rev{\textbf{0.0195}} \\
DANTEStocks & $+0.066$ & 8/2 & \rev{\textbf{0.0195}} \\
pportal-ner & $+0.066$ & 8/2 & \rev{\textbf{0.0195}} \\
cachacaNER & $+0.070$ & 8/2 & \rev{\textbf{0.0098}} \\
mini\_harem\_cat. & $+0.070$ & 9/1 & \rev{\textbf{0.0059}} \\
lener & $+0.071$ & 9/1 & \rev{\textbf{0.0059}} \\
\bottomrule
\end{tabular}

\caption{\rev{Portuguese Pipeline minus Joint macro-F1 after
omitting each corpus. W/L counts wins and losses among the ten remaining
corpora. Bold marks uncorrected exploratory Wilcoxon $p<.05$.}}
\label{app:tab:loo}
\end{table}

\section{\rev{Portuguese output-layer parameter counts}}
\label{app:params}

\rev{The output-layer counts document the capacity of the two single-encoder
systems. Table~\ref{app:tab:params} reports their head sizes for every
Portuguese corpus.}

The joint tagger predicts $2k{+}1$ BIO labels from a $768$-dimensional hidden
state, whereas the multi-task control predicts three boundary labels and $k$
types through separate heads, for $k{+}3$ outputs. Because all corpora have
$k>2$, the multi-task control has fewer head parameters in every case, with
reductions ranging from $27.3\%$ to $45.8\%$ as $k$ increases.

\rev{Joint and Multi-task share the same encoder, accounting for $109$M
parameters. Their parameter-count difference is confined to the output
heads, while Pipeline uses two encoders. These counts complement the
performance comparison in \S\ref{sec:capacity}, where Multi-task obtains
macro-F1 gains similar to Pipeline.}

\begin{table}[!htbp]
\centering
\small
\setlength{\tabcolsep}{3pt}
\begin{tabular}{@{}lrrrr@{}}
\toprule
Corpus & $k$ & \rev{\shortstack{Joint\\head}} & \rev{\shortstack{Multi-task\\heads}} & \rev{\shortstack{Parameter\\change}} \\
\midrule
bete & 13 & 20,763 & 12,304 & $-40.7\%$ \\
cachacaNER & 17 & 26,915 & 15,380 & $-42.9\%$ \\
DANTEStocks & 9 & 14,611 & 9,228 & $-36.8\%$ \\
geocorpus & 29 & 45,371 & 24,608 & $-45.8\%$ \\
harem\_cat. & 10 & 16,149 & 9,997 & $-38.1\%$ \\
lener & 6 & 9,997 & 6,921 & $-30.8\%$ \\
mini\_harem\_cat. & 10 & 16,149 & 9,997 & $-38.1\%$ \\
parish\_mem. & 15 & 23,839 & 13,842 & $-41.9\%$ \\
pportal-ner & 5 & 8,459 & 6,152 & $-27.3\%$ \\
ulysses\_cat. & 7 & 11,535 & 7,690 & $-33.3\%$ \\
ulysses\_types & 16 & 25,377 & 14,611 & $-42.4\%$ \\
\bottomrule
\end{tabular}

\caption{\rev{Output-head parameter counts for Portuguese,
excluding the shared encoder; $k$ is the number of entity types. Parameter
change is Multi-task relative to Joint.}}
\label{app:tab:params}
\end{table}

\section{Fold-level dispersion}
\label{app:folds}

\rev{The Portuguese results are averages over five cross-validation folds.}
Table~\ref{app:tab:folds} reports the corresponding \rev{Portuguese} standard deviations,
providing the fold-level variability behind the aggregate scores.

Macro-F1 is more variable than micro-F1 across folds ($0.029$ versus
$0.015$, averaged over systems and corpora). The difference is particularly
large in some datasets: \texttt{DANTEStocks}, for example, has a micro-F1
standard deviation of $0.002$ and a macro-F1 standard deviation of $0.053$.
This follows from the weighting scheme of macro-F1, where rare types receive
the same contribution as frequent ones and individual errors on low-support
types can have a larger effect. For this reason, we complement aggregate
macro-F1 comparisons with the support-threshold analysis in
Table~\ref{app:tab:thresh}.

\rev{The standard deviations summarize variation across folds within each
corpus. The system comparisons use corpus means, while the type-level
analyses average repeated folds and account for corpus grouping as
described in \S\ref{sec:typelevel}.}

\begin{table*}[t]
\centering
\small
\setlength{\tabcolsep}{3.5pt}
\begin{tabular}{@{}lrrrrrrrr@{}}
\toprule
\multirow{2}{*}{Corpus} & \multicolumn{4}{c}{micro-F1} & \multicolumn{4}{c}{macro-F1} \\
\cmidrule(lr){2-5}\cmidrule(lr){6-9}
& \rev{Joint} & \rev{\shortstack{Multi-\\task}} & \rev{Pipeline} & \rev{\shortstack{Pipeline\\+ verif.}} & \rev{Joint} & \rev{\shortstack{Multi-\\task}} & \rev{Pipeline} & \rev{\shortstack{Pipeline\\+ verif.}} \\
\midrule
bete & .038 & .018 & .024 & .024 & .011 & .032 & .029 & .024 \\
cachacaNER & .005 & .007 & .006 & .004 & .008 & .009 & .007 & .007 \\
DANTEStocks & .002 & .004 & .003 & .002 & .053 & .052 & .035 & .045 \\
geocorpus & .014 & .017 & .014 & .010 & .009 & .016 & .030 & .026 \\
harem\_cat. & .034 & .016 & .014 & .012 & .046 & .030 & .044 & .036 \\
lener & .005 & .011 & .009 & .009 & .008 & .014 & .011 & .010 \\
mini\_harem\_cat. & .032 & .025 & .040 & .031 & .043 & .029 & .049 & .037 \\
parish\_mem. & .011 & .015 & .024 & .022 & .018 & .021 & .015 & .013 \\
pportal-ner & .009 & .008 & .008 & .006 & .041 & .043 & .018 & .032 \\
ulysses\_cat. & .022 & .020 & .022 & .019 & .047 & .036 & .042 & .048 \\
ulysses\_types & .019 & .013 & .011 & .014 & .057 & .031 & .043 & .033 \\
\midrule
Mean & .017 & .014 & .016 & .014 & .031 & .028 & .029 & .028 \\
\bottomrule
\end{tabular}

\caption{\rev{Portuguese standard deviations across five
folds, reported separately for micro- and macro-F1; their mean scores appear
in Table~\ref{tab:main}.}}
\label{app:tab:folds}
\end{table*}

\section{\rev{Corpus documentation}}
\label{app:corpora}

\begin{revision}
Table~\ref{tab:corpora} brings together the linguistic characteristics and
partition statistics of the Portuguese collection. Panel (a) identifies
the domains, varieties and registers, while panel (b) summarizes the
annotation inventories and the data available for training and evaluation.
\end{revision}

\begin{table*}[!t]
\centering
\small
\setlength{\tabcolsep}{5pt}
\begin{tabular*}{\textwidth}{@{\extracolsep{\fill}}llll@{}}
\toprule
\multicolumn{4}{@{}l}{\rev{\textbf{(a) Corpus characteristics}}} \\
\addlinespace[3pt]
Corpus & Domain & \rev{Portuguese variety} & \rev{Textual register} \\
\midrule
bete & Medicine & Brazilian$^{\ast}$ & Health-forum Q\&A \\
cachacaNER & Beverage & Brazilian & Product/technical text \\
DANTEStocks & Finance & Brazilian & Social media (tweets) \\
geocorpus & Geoscience & Brazilian$^{\ast}$ & Scientific literature \\
harem\_cat. & General & Mixed BR/PT & News, mixed genres \\
lener & Legal & Brazilian & Legislation, case law \\
mini\_harem\_cat. & General & Mixed BR/PT & News, mixed genres \\
parish\_memories & Historical & European (1758) & Historical records \\
pportal-ner & Literature & Mixed BR/PT & Literary fiction \\
ulysses\_cat. & Legislative & Brazilian & Legislative bills \\
ulysses\_types & Legislative & Brazilian & Legislative bills \\
\bottomrule
\end{tabular*}

\medskip
\begin{tabular*}{\textwidth}{@{\extracolsep{\fill}}lrrrrrr@{}}
\toprule
\multicolumn{7}{@{}l}{\rev{\textbf{(b) Partitions and entity inventories}}} \\
\addlinespace[3pt]
\multirow{2}{*}{Corpus} & \multicolumn{1}{c}{\rev{Inventory}} & \multicolumn{3}{c}{\rev{Sentences}} & \multicolumn{2}{c}{\rev{Gold mentions}} \\
\cmidrule(lr){2-2}\cmidrule(lr){3-5}\cmidrule(lr){6-7}
& \rev{Types ($k$)} & Train & Dev & Test & \rev{Total} & \rev{\shortstack{Median\\per type}} \\
\midrule
bete & 13 & \rev{252.0} & \rev{28.8} & \rev{70.2} & 3{,}404 & \rev{17.6} \\
cachacaNER & 17 & \rev{4{,}356.6} & \rev{485.0} & \rev{1{,}210.4} & 13{,}449 & \rev{121.8} \\
DANTEStocks & 9 & \rev{2{,}625.4} & \rev{291.4} & \rev{729.2} & 16{,}090 & \rev{253.2} \\
geocorpus & 29 & \rev{3{,}035.6} & \rev{338.0} & \rev{843.4} & 7{,}146 & \rev{27.0} \\
harem\_cat. & 10 & \rev{2{,}574.0} & \rev{286.0} & \rev{715.0} & 3{,}816 & \rev{65.0} \\
lener & 6 & \rev{5{,}270.8} & \rev{586.0} & \rev{1{,}464.2} & 9{,}685 & \rev{300.9} \\
mini\_harem\_cat. & 10 & \rev{1{,}888.4} & \rev{210.0} & \rev{524.6} & 2{,}814 & \rev{42.6} \\
parish\_memories & 15 & \rev{1{,}305.2} & \rev{146.0} & \rev{362.8} & 4{,}528 & \rev{42.0} \\
pportal-ner & 5 & \rev{2{,}180.8} & \rev{241.6} & \rev{605.6} & 4{,}766 & \rev{54.2} \\
ulysses\_cat. & 7 & \rev{1{,}917.0} & \rev{213.4} & \rev{532.6} & 3{,}204 & \rev{96.6} \\
ulysses\_types & 16 & \rev{1{,}917.0} & \rev{213.4} & \rev{532.6} & 3{,}201 & \rev{30.5} \\
\bottomrule
\end{tabular*}
\caption{\rev{Portuguese corpus documentation. Panel (a) describes domains,
language varieties and registers. In panel (b), sentence counts and test-set
medians per type are averaged over the five folds. Inventory
size $k$ and total gold mentions refer to the combined training, development
and test pool, excluding the reserved holdout.
$^{\ast}$The Bete and GeoCorpus variety labels are inferred from author
affiliation and domain rather than independently verified.}}
\label{tab:corpora}
\label{app:tab:splits}
\end{table*}

\begin{revision}
The collection includes Brazilian, European and mixed Portuguese sources.
Parish Memories represents eighteenth-century European Portuguese, while
HAREM and PPortal-NER include material from Brazil and Portugal. The Bete
and GeoCorpus variety assignments are inferred and remain marked in the
table. These descriptions help locate the resources within the collection.

Registers range from financial social-media posts and health-forum
responses to scientific, technical, legislative, historical and literary
texts. The partition and inventory counts show how this domain variation
is accompanied by differences in corpus size and type frequency.
Development data support checkpoint selection, and the test partitions
supply the reported scores.

The source documentation does not provide a common set of demographic
annotations for speakers or authors. The metadata therefore describe
textual provenance, register and entity inventories. Assessing demographic
coverage would require further information about the people represented
in each resource.
\end{revision}

\begin{revision}
Table~\ref{tab:english-corpus-stats} documents English corpus characteristics,
entity inventories and partition statistics. The counts reflect our prepared,
repartitioned corpora, with the MedMentions sample and the five CrossNER
domain collections reported separately.
\end{revision}

\begin{table*}[!t]
\begin{revision}
\centering
\small
\setlength{\tabcolsep}{5pt}
\begin{tabular*}{\textwidth}{@{\extracolsep{\fill}}llll@{}}
\toprule
\multicolumn{4}{@{}l}{\textbf{(a) Corpus characteristics}} \\
\addlinespace[3pt]
Corpus & Domain & English variety & Textual register \\
\midrule
AjMC (EN)$^{\dagger}$ & Classical studies & Unspecified & Scholarly commentaries \\
CleanCoNLL & General & Unspecified & News articles \\
CrossNER AI & Artificial intelligence & Unspecified & Encyclopedic text \\
CrossNER literature & Literature & Unspecified & Encyclopedic text \\
CrossNER music & Music & Unspecified & Encyclopedic text \\
CrossNER politics & Politics & Unspecified & Encyclopedic text \\
CrossNER science & Natural science & Unspecified & Encyclopedic text \\
HIMERA & Medical history & Unspecified & Medical articles/reports \\
HIPE-2020 (EN) & Historical & Unspecified & Newspaper articles \\
MedMentions (sample) & Biomedicine & Unspecified & Titles and abstracts \\
WNUT-17 & General & Unspecified & Social media, web posts \\
\bottomrule
\end{tabular*}

\medskip
\begin{tabular*}{\textwidth}{@{\extracolsep{\fill}}lrrrrrr@{}}
\toprule
\multicolumn{7}{@{}l}{\textbf{(b) Partitions and entity inventories}} \\
\addlinespace[3pt]
\multirow{2}{*}{Corpus} & \multicolumn{1}{c}{Inventory} & \multicolumn{3}{c}{Sentences} & \multicolumn{2}{c}{Gold mentions} \\
\cmidrule(lr){2-2}\cmidrule(lr){3-5}\cmidrule(lr){6-7}
& Types ($k$) & Train & Dev & Test & Total & \shortstack{Median\\per type} \\
\midrule
AjMC (EN)$^{\dagger}$ & 9 & 1{,}053.2 & 118.0 & 292.8 & 2{,}281 & 12.2 \\
CleanCoNLL & 4 & 12{,}066.2 & 1{,}341.0 & 3{,}351.8 & 30{,}186 & 1{,}656.2 \\
CrossNER AI & 14 & 565.6 & 67.2 & 158.2 & 3{,}498 & 55.0 \\
CrossNER literature & 12 & 590.2 & 65.0 & 163.8 & 4{,}408 & 52.8 \\
CrossNER music & 13 & 590.0 & 66.0 & 164.0 & 5{,}723 & 75.0 \\
CrossNER politics & 9 & 896.0 & 102.4 & 249.6 & 8{,}088 & 187.2 \\
CrossNER science & 17 & 755.8 & 84.2 & 210.0 & 5{,}850 & 59.6 \\
HIMERA & 7 & 1{,}809.0 & 201.4 & 502.6 & 6{,}711 & 184.2 \\
HIPE-2020 (EN) & 5 & 1{,}021.2 & 114.0 & 283.8 & 1{,}350 & 36.8 \\
MedMentions (sample) & 21 & 1{,}752.8 & 198.4 & 487.8 & 10{,}914 & 25.6 \\
WNUT-17 & 6 & 3{,}613.2 & 402.0 & 1{,}003.8 & 3{,}423 & 75.6 \\
\bottomrule
\end{tabular*}

\caption{English corpus documentation. Panel (a) describes domains and
registers; regional English varieties are left unspecified. In panel (b),
sentence counts and test-set medians per type are averaged over the five
folds. Inventory size $k$ and total gold mentions refer to the
combined training, development and test pool, excluding the reserved
holdout. $^{\dagger}$Four AjMC types with insufficient sentence support for
split construction were excluded during preparation.}
\label{tab:english-corpus-stats}
\end{revision}
\end{table*}

\end{document}